\documentclass{article}

\usepackage[final]{corl_2026} 

\makeatletter
\renewcommand{\@noticestring}{CoRL 2026 Workshop G2A: From Generative Models to Robot Actions, Austin TX, USA.}
\makeatother

\usepackage[T1]{fontenc}
\usepackage[utf8]{inputenc}
\usepackage{amsmath}
\usepackage{amssymb}
\usepackage{graphicx}
\usepackage{booktabs}
\usepackage{multirow}
\usepackage{xcolor}

\newcommand{\datasetURL}{\url{https://stillrot.github.io/papers/ntu60-audio/}}

\newcommand{\chat}{\hat{c}}

\title{Does Synthesized Audio Help Action Recognition\\
Beyond Its Predicted Label?}

\author{
  Dongsik~Yoon, Jongeun~Kim, Bogyung~Park, Sukyung~Kim, Suntae~Hwang\\
  HDC LABS, Republic of Korea\\
  \texttt{kevinds1106@hdc-labs.com}
}
\hypersetup{pdfauthor={Dongsik Yoon, Jongeun Kim, Bogyung Park, Sukyung Kim, Suntae Hwang}}

\begin{document}
\maketitle

\begin{abstract}
Pretrained generative models are increasingly used to support robot learning, but a downstream gain does not by itself identify which component of a generation pipeline provides the benefit. We study this attribution problem in a controlled human-action recognition setting. We synthesize audio for every clip of NTU RGB+D~60 with a quality-gated pipeline (Qwen3-VL prompting followed by MMAudio); an RGB+audio recognizer trained on it improves over a reproduced RGB-only baseline on X-Sub and loses accuracy significantly when its audio is removed (McNemar $p<10^{-7}$). However, a waveform-free control that directly provides the action label predicted by the vision-language model during synthesis achieves slightly higher accuracy (95.89\% vs.\ 95.78\% on X-Sub; 98.23\% vs.\ 98.18\% on X-View) with no statistically significant difference on either protocol ($p=0.43$ and $0.66$), and label smoothing without any audio performs comparably. We release the dataset and propose adaptations of this comparison for evaluating generative priors in robot learning, leaving their policy-level validation to future work.
\end{abstract}


\section{Introduction}
\label{sec:intro}

Pretrained generative models are increasingly used to support robot learning through imagined visual plans and augmented observations~\citep{du2023unipi,yu2023rosie,chen2023genaug}. Their downstream utility, however, does not by itself identify which component of the generation pipeline provides the benefit. A generated signal may convey useful structure through its content, transmit semantic information supplied by its conditioning, or alter the learner's regularization. Distinguishing these explanations matters when attributing improvements to generative priors. We examine this attribution problem in a controlled human-action recognition setting, asking whether synthesized audio improves recognition beyond directly providing the generator's predicted action label.

In the case we report, conventional comparisons suggested a benefit, but did not establish its source. We study human action recognition, a perception task relevant to human-centered robotics~\citep{kong2022survey}, on NTU RGB+D~60~\citep{shahroudy2016ntu}, a fixed-viewpoint benchmark recorded without audio. We synthesized an audio track for every clip with a chain of pretrained generative models. A vision-language model (Qwen3-VL~\citep{bai2025qwen3}) describes the clip and proposes candidate action labels. A video-to-audio model (MMAudio~\citep{cheng2025mmaudio}) renders a waveform conditioned on the video and that description. A quality gate regenerates samples that fail production-quality, cleanness, or synchronization thresholds. An RGB+audio recognizer trained on the result shows gains under baseline comparisons and test-time perturbations. It outperforms a reproduced RGB-only baseline (McNemar $p<10^{-4}$ on X-Sub), removing its audio at test time causes a highly significant drop ($p<10^{-7}$ on X-Sub), and shuffling audio across classes hurts while shuffling it within classes does not.

The synthesis pipeline, however, conditions every waveform on a class hypothesis~$\chat$ produced by the vision-language model. We therefore ran a \emph{predicted-label control}: we replace the audio features with a learned, waveform-free embedding of~$\chat$ and keep everything else fixed. We also train an RGB-only model with label smoothing as a regularization control; it performs comparably to the full audio model.

Our study provides a perception-level case study for evaluating generative priors. We use ``action'' to denote human activity categories, and do not evaluate executable robot actions or closed-loop control. In the evaluated setting, a waveform-free embedding of the generator's predicted label achieves slightly higher accuracy than synthesized audio (95.89\% vs.\ 95.78\% on X-Sub; 98.23\% vs.\ 98.18\% on X-View), with no statistically significant difference detected on either protocol ($p=0.43$ and $0.66$). This motivates testing what generated content contributes beyond accessible semantic conditioning. We propose adaptations of this comparison for robot learning, while leaving their policy-level validation to future work. Our contributions are:
\begin{itemize}
  \item A negative result, supported by paired statistical tests on two protocols, finding no statistically significant advantage of synthesized audio over a waveform-free predicted-label control in the evaluated setting (Sec.~\ref{sec:control}).
  \item NTU60-AUDIO, a quality-gated synthesized audio extension of NTU RGB+D~60, released so that the result can be reproduced and extended\footnote{Dataset and audio samples: \datasetURL} (Sec.~\ref{sec:setup}).
  \item A short control protocol for evaluating generated training signals (conditioning-matched, within-condition-shuffle, regularization-matched, and oracle controls with paired tests) and proposed adaptations for evaluating generative priors in robot learning (Sec.~\ref{sec:discussion}).
\end{itemize}

\section{Related Work}
\label{sec:related}

\textbf{Generative priors for robot learning.}
UniPi converts text-conditioned video plans into executable actions using an inverse dynamics model~\citep{du2023unipi}. ROSIE and GenAug instead augment observations associated with robot demonstrations to improve generalization to new objects and scenes~\citep{yu2023rosie,chen2023genaug}. In perception, images generated by text-to-image diffusion models have been used to train recognizers~\citep{he2023synthetic,sariyildiz2023fake}, and automated pipelines generate and curate domain-specific synthetic datasets to reduce the gap between pretraining and deployment environments~\citep{yoon2026prompts}. These approaches illustrate distinct benefits of generated content, including planning structure, observation diversity, and coverage of target domains. Our study addresses a narrower attribution question: whether a generated auxiliary modality improves prediction beyond a direct representation of the semantic label used during synthesis. We do not evaluate these methods or infer that their gains arise from the mechanism observed here.

\textbf{Audio-visual action recognition and neural Foley.}
Audio is known to help action recognition in egocentric~\citep{damen2018scaling,huh2023epicsounds} and in-the-wild video~\citep{arandjelovic2017look,chen2020vggsound}, where sound co-occurs naturally with the visual stream. Fixed-viewpoint indoor benchmarks such as NTU RGB+D~\citep{shahroudy2016ntu,liu2019ntu120} were designed around RGB, depth, and skeletons and contain no audio. Video-to-audio models~\citep{iashin2021taming,luo2023difffoley,kang2023falle,zhang2025foleycrafter,lee2024videofoley,cheng2025mmaudio} now synthesize semantically and temporally plausible sound for silent video, and learned quality metrics~\citep{tjandra2025audiobox,deshmukh2024pam,shvetsova2023synchformer} make large-scale filtering practical. Together, they make it possible to ask whether synthesized audio improves recognition beyond its semantic conditioning.

\textbf{Recorded versus synthesized sensory signals.}
Recorded audio can provide feedback about interaction events that are difficult to observe visually, as demonstrated in robotic manipulation with vision, contact microphones, and touch~\citep{li2022seehearfeel}. Synthesized audio is inferred from existing inputs and a pretrained model rather than measured from the current interaction. We therefore evaluate its predictive utility separately from claims that it supplies additional measured sensory evidence. Since NTU RGB+D contains no recorded audio, our experiments do not establish whether synthesized audio can substitute for real audio.

\textbf{Shortcuts and multimodal pitfalls.}
Deep networks readily exploit whichever signal predicts the label most cheaply~\citep{geirhos2020shortcut}, and adding a modality does not guarantee that a network uses it as intended~\citep{wang2020makes}. Small accuracy gains can also arise from regularization alone, for example label smoothing~\citep{szegedy2016rethinking,muller2019labelsmoothing}. These observations motivate separating three claims that are often reported together: that a model with an added signal performs better (\emph{performance gain}), that its predictions depend on that signal, for instance under test-time ablation (\emph{modality dependence}), and that the content of the signal is what produces the gain (\emph{attribution}). The first two can hold while the third does not, and this is the situation we examine.

\section{Setup: Generating a Missing Modality}
\label{sec:setup}

\subsection{NTU60-AUDIO}
\label{sec:dataset}

NTU RGB+D~60 provides RGB video and skeletons but no audio channel. We synthesize one audio track per clip in three stages.

\textbf{Prompted video-to-audio synthesis.}
Qwen3-VL-8B-Instruct~\citep{bai2025qwen3} receives eight uniformly sampled frames and a prompt that asks for a short action description and plausible accompanying sound events (e.g., impacts, footsteps, coughing). To limit label drift, the prompt contains the list of NTU60 class names, and the model returns its Top-$k$ labels alongside the description. MMAudio~\citep{cheng2025mmaudio} then generates a mono 44.1\,kHz waveform conditioned on the video and the generated text. We denote the vision-language model's Top-1 label by~$\chat$; it is stored per clip as synthesis metadata. This quantity is central to Sec.~\ref{sec:control}: \emph{by construction, every waveform is conditioned on a class hypothesis}.

\textbf{Multi-metric quality gate.}
Each waveform is scored for production quality (the PQ axis of Audiobox-Aesthetics~\citep{tjandra2025audiobox}), perceptual cleanness (PAM~\citep{deshmukh2024pam}, a CLAP-based~\citep{elizalde2022clap} metric), and audio--video synchronization (the zero-offset probability of Synchformer~\citep{shvetsova2023synchformer}). The threshold for each metric is its 5th percentile on a stratified 10\% subset (5,661 clips).

\textbf{Quality-aware regeneration.}
A clip is regenerated, up to three attempts in total, until all three metrics pass. Of all clips, 85.9\% passed on the first attempt, 9.8\% after one regeneration, and 2.4\% after two; for the remaining 1.9\% we keep the candidate with the highest normalized average score. In the final dataset, 4.75\% of clips remain below at least one threshold (Audiobox-Aesthetics 2.16\%, Synchformer 2.09\%, PAM 0.57\%).

\subsection{Audiovisual recognizer}
\label{sec:model}

\begin{figure}[t]
  \centering
  \includegraphics[width=0.92\linewidth]{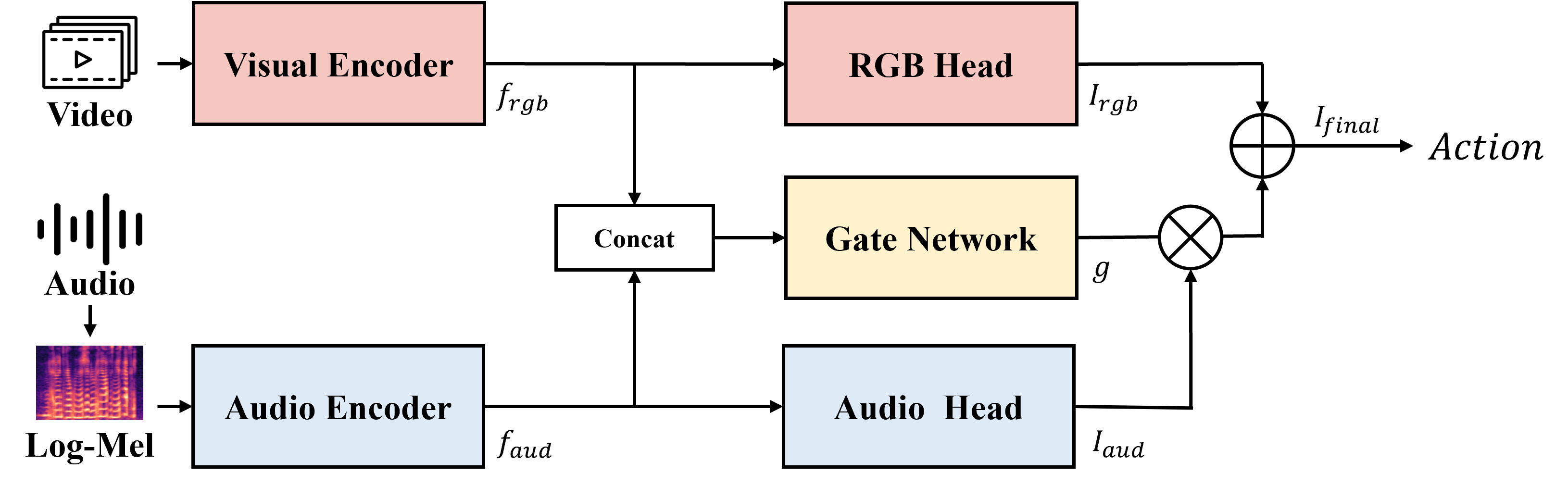}
  \caption{Audiovisual recognizer with residual logit fusion. The audio logits are added to the RGB logits through a scalar gate~$g$ initialized near zero, so the model starts as an RGB-only recognizer. In Sec.~\ref{sec:control}, only the source of $\mathbf{f}_{aud}$ is changed.}
  \label{fig:architecture}
\end{figure}

The recognizer (Fig.~\ref{fig:architecture}) is designed to preserve RGB performance and to stay robust to imperfect synthetic audio. The visual encoder $E_{rgb}$ is an X3D~\citep{feichtenhofer2020x3d} backbone with the Temporal Shift Module~\citep{lin2019tsm}, following EPAM-Net~\citep{epam}. Audio is resampled to 32\,kHz and converted to a 128-bin log-mel spectrogram with a 10\,ms hop, then encoded by $E_{aud}$, a MobileNetV3-Large~\citep{howard2019mobilenetv3} network with the MN04 width scaling of EfficientAT~\citep{efficientat1,efficientat2}, trained from scratch. Separate heads produce logits $\mathbf{l}_{rgb}=C_{rgb}(\mathbf{f}_{rgb})$ and $\mathbf{l}_{aud}=C_{aud}(\mathbf{f}_{aud})$, and a small gate network predicts a single scalar weight shared across classes:
\begin{equation}
  g = \sigma\big(G([\mathbf{f}_{rgb};\mathbf{f}_{aud}])\big), \qquad
  \mathbf{l}_{final} = \mathbf{l}_{rgb} + g\,\mathbf{l}_{aud}.
\end{equation}
The gate is initialized so that $g\approx 0$, so the model begins as an RGB-only recognizer; $g$ is then learned jointly under the classification losses and the gate regularizer in Eq.~\eqref{eq:loss}, which pulls it toward an annealed target $\mu$. We train with
\begin{equation}
  \mathcal{L} = \mathcal{L}_{main}(\mathbf{l}_{final},\tilde{y})
  + \alpha_{rgb}\,\mathcal{L}_{CE}(\mathbf{l}_{rgb},\tilde{y})
  + \alpha_{aud}\,\mathcal{L}_{CE}(\mathbf{l}_{aud},y)
  + \beta\,(g-\mu)^2,
  \label{eq:loss}
\end{equation}
where $\tilde{y}$ is the Mixup~\citep{zhang2017mixup} target and the gate target $\mu$ is annealed linearly from 0.05 to 0.15. Both encoders are trained from scratch with SGD (learning rate 0.05, weight decay $3\times10^{-4}$, cosine schedule, 60 epochs) on 16-frame $224\times224$ clips with the spatial preprocessing of EPAM-Net. The model has 2.68M parameters, compared with 2.01M for the RGB-only EPAM-Net.

\section{Conventional Evidence of a Benefit}
\label{sec:gain}

\begin{table}[t]
  \centering
  \caption{Comparison with RGB-based methods on NTU60 (Top-1, \%). \emph{w/o QC}: trained on single-pass audio without quality-aware regeneration. EPAM-Net is our direct RGB-only baseline, reproduced under identical training conditions.}
  \label{tab:sota}
  \small
  \begin{tabular}{lcccc}
    \toprule
    \textbf{Method} & \textbf{Modality} & \textbf{X-Sub} & \textbf{X-View} & \textbf{Params (M)} \\
    \midrule
    Tran et al.~\citep{tran2015}       & RGB & 63.5  & 70.3  & 78.4 \\
    Baradel et al.~\citep{baradel2018} & RGB & 86.6  & 93.2  & ---  \\
    Zhu et al.~\citep{zhu2019}         & RGB & 93.2  & 97.7  & 33.0 \\
    Vyas et al.~\citep{vyas2020}       & RGB & 88.9  & 86.3  & ---  \\
    Cheng et al.~\citep{cheng2022}     & RGB & 91.9  & 95.4  & ---  \\
    ViewCLR~\citep{viewclr}            & RGB & 89.7  & 94.1  & ---  \\
    Shah et al.~\citep{shah2023}       & RGB & 91.4  & 98.0  & ---  \\
    DVANet~\citep{dvanet}              & RGB & 93.4  & \textbf{98.2} & 40.5 \\
    VT-LVLM-AR~\citep{li2025}          & RGB & 94.1  & 96.8  & ---  \\
    EPAM-Net~\citep{epam}              & RGB & 94.89 & 97.82 & 2.01 \\
    \midrule
    Ours (w/o QC)                      & RGB+Audio & 95.45 & 97.73 & \multirow{2}{*}{2.68} \\
    Ours                               & RGB+Audio & \textbf{95.54} & 97.88 & \\
    \bottomrule
  \end{tabular}
\end{table}

\begin{table}[t]
  \centering
  \caption{Test-time perturbations of the trained audiovisual model. $\Delta$: Top-1 change from Full (pp). $p$: McNemar's exact test against Full; $b/c$: samples that only Full / only the variant classifies correctly. \emph{Audio-shuffle} permutes audio across all clips; \emph{Class-shuffle} permutes it only within each class, preserving class-level information while removing instance-level alignment.}
  \label{tab:ablation}
  \small
  \setlength{\tabcolsep}{3pt}
  \begin{tabular}{l cccc cccc}
    \toprule
    & \multicolumn{4}{c}{\textbf{X-Sub}} & \multicolumn{4}{c}{\textbf{X-View}} \\
    \cmidrule(lr){2-5}\cmidrule(lr){6-9}
    \textbf{Setting} & \textbf{Top-1} & $\boldsymbol{\Delta}$ & $\boldsymbol{p}$ & $b/c$ & \textbf{Top-1} & $\boldsymbol{\Delta}$ & $\boldsymbol{p}$ & $b/c$ \\
    \midrule
    Full          & 95.54 & ---     & ---                  & ---   & 97.88 & ---     & ---                  & --- \\
    Audio-zero    & 95.22 & $-$0.32 & $4.6{\times}10^{-8}$ & 72/20 & 97.72 & $-$0.16 & $1.1{\times}10^{-4}$ & 42/13 \\
    Gate-zero     & 95.28 & $-$0.26 & $8.9{\times}10^{-7}$ & 60/17 & 97.70 & $-$0.18 & $2.0{\times}10^{-6}$ & 41/8 \\
    Audio-shuffle & 95.29 & $-$0.25 & $3.8{\times}10^{-5}$ & 69/28 & 97.69 & $-$0.19 & $1.1{\times}10^{-5}$ & 49/14 \\
    Class-shuffle & 95.63 & $+$0.10 & 0.081                & 29/45 & 97.93 & $+$0.05 & 0.19                 & 23/34 \\
    \bottomrule
  \end{tabular}
\end{table}

Tables~\ref{tab:sota} and~\ref{tab:ablation} show the evidence that, before the control in Sec.~\ref{sec:control}, we took as support for the usefulness of synthesized audio. Here and in Sec.~\ref{sec:control}, models are compared with McNemar's exact test on paired per-sample predictions~\citep{mcnemar1947,dietterich1998approximate}, which accounts for all models being evaluated on the same test clips; we report the discordant counts $b/c$ (clips that only the first or only the second model classifies correctly).

\textbf{(i) It beats the RGB-only baseline.}
With only 0.67M additional parameters, the audiovisual model reaches 95.54\% on X-Sub and 97.88\% on X-View, compared with 94.89\% and 97.82\% for the reproduced EPAM-Net baseline. The X-View difference is negligible, but on X-Sub the paired predictions differ substantially: the audiovisual model alone is correct on 417 test clips and EPAM-Net alone on 307 (McNemar $p=4.9\times10^{-5}$; Table~\ref{tab:disagree}).

\textbf{(ii) Audio quality matters.}
Training on single-pass audio without regeneration lowers accuracy to 95.45\% (X-Sub) and 97.73\% (X-View).

\textbf{(iii) Removing audio hurts.}
Zeroing the audio input or forcing the gate to zero at test time causes highly significant drops on both protocols.

\textbf{(iv) Class structure matters.}
Shuffling audio across clips hurts significantly, while shuffling it within each class does not change accuracy significantly.

In the terms of Sec.~\ref{sec:related}, (i)--(iv) establish a performance gain and a dependence on the audio input. They do not establish attribution, that is, that the acoustic content is the source of the gain. Moreover, no accuracy loss from within-class shuffling was detected. The next section tests whether the acoustic content adds accuracy beyond the label that accompanied its generation.

\section{A Predicted-Label Control}
\label{sec:control}

\textbf{Evaluation question.}
We test whether the full audiovisual model achieves higher accuracy than a waveform-free embedding of the generator's predicted class label. We compare paired predictions using McNemar's exact test; this comparison and test were specified before the control runs. A non-significant result is interpreted as no detected accuracy advantage in the evaluated run, rather than evidence of equivalence or the absence of information in the generated audio.

\textbf{Variants.}
All variants keep $E_{rgb}$, both heads, the gate, the fusion rule, the loss, and every training hyperparameter identical to the full model; only the source of $\mathbf{f}_{aud}$ changes.
\begin{itemize}
  \item \textbf{PCE-pred} (per-class embedding, predicted label; primary control). $\mathbf{f}_{aud} := \mathrm{Embed}[\chat]$, where $\mathrm{Embed}$ is a learnable table of 60 vectors with the same dimension as $\mathbf{f}_{aud}$, trained jointly with the rest of the model. $\chat$ is the fixed synthesis metadata from Sec.~\ref{sec:dataset}; it is identical at training and test time, is never recomputed from the trained model, and uses no ground-truth label at test time. The control matches the generator's predicted class label, not its full conditioning inputs. It therefore tests the added predictive benefit of the synthesized waveform over this label representation, rather than isolating the contribution of every conditioning component.
  \item \textbf{PCE-oracle} (ground-truth label; upper bound only). $\mathbf{f}_{aud} := \mathrm{Embed}[y]$. Because this uses the test label, it is not a deployable model; it bounds what a perfect class prior can contribute through the same fusion pathway.
  \item \textbf{RGB+LS} (regularization control). The audio branch receives zeros during training and test, and the cross-entropy terms use label smoothing~\citep{szegedy2016rethinking}. We report $\epsilon=0.05$, the best-performing of the values we ran. This value was selected by test accuracy rather than on a held-out split, which favors this control.
  \item \textbf{Full} and \textbf{Audio-zero} are re-run as references.
\end{itemize}

\textbf{Setting.}
All control runs use seed 0 and a global batch of 128 (4 GPUs $\times$ 32), compared with 224 (7 $\times$ 32) for Sec.~\ref{sec:gain}. Under this setting, Full reaches 95.78\% (X-Sub) and 98.18\% (X-View), close to the original 95.54\% and 97.88\%. All variants share the setting, so the paired comparisons are internally valid.

\begin{table}[t]
  \centering
  \caption{Predicted-label control (seed 0). $\Delta$ and McNemar $p$ are computed against Full of the same run; $b/c$: samples that only Full / only the variant classifies correctly. \textbf{GT@test}: uses the ground-truth label at test time. RGB+LS uses $\epsilon=0.05$. The waveform-free PCE-pred shows no significant difference from Full on either protocol.}
  \label{tab:control}
  \small
  \setlength{\tabcolsep}{2.6pt}
  \begin{tabular}{l c cccc cccc}
    \toprule
    & & \multicolumn{4}{c}{\textbf{X-Sub}} & \multicolumn{4}{c}{\textbf{X-View}} \\
    \cmidrule(lr){3-6}\cmidrule(lr){7-10}
    \textbf{Variant} & \textbf{GT@test} & \textbf{Top-1} & $\boldsymbol{\Delta}$ & $\boldsymbol{p}$ & $b/c$ & \textbf{Top-1} & $\boldsymbol{\Delta}$ & $\boldsymbol{p}$ & $b/c$ \\
    \midrule
    Full                   & no  & 95.78 & ---     & ---                   & ---    & 98.18 & ---     & ---                   & --- \\
    Audio-zero             & no  & 95.46 & $-$0.32 & $6.7{\times}10^{-8}$  & 73/21  & 98.01 & $-$0.17 & $3.3{\times}10^{-6}$  & 40/8 \\
    \textbf{PCE-pred}      & no  & \textbf{95.89} & $+$0.12 & \textbf{0.43} & 254/273 & \textbf{98.23} & $+$0.05 & \textbf{0.66} & 162/171 \\
    RGB+LS                 & no  & 95.82 & $+$0.04 & 0.79                  & 246/253 & 98.09 & $-$0.09 & 0.39                  & 178/161 \\
    \midrule
    PCE-oracle             & yes & 99.22 & $+$3.45 & $2.0{\times}10^{-117}$ & 66/634 & 99.70 & $+$1.53 & $1.2{\times}10^{-57}$ & 40/329 \\
    \bottomrule
  \end{tabular}
\end{table}

\textbf{Results.}
Table~\ref{tab:control} gives four findings.
\textbf{(1) The audio branch is not inert.} Full again beats Audio-zero on both protocols ($p=6.7\times10^{-8}$ and $3.3\times10^{-6}$), reproducing Sec.~\ref{sec:gain}.
\textbf{(2) A waveform-free label embedding performs on par with the audio.} PCE-pred reaches 95.89\% on X-Sub and 98.23\% on X-View versus 95.78\% and 98.18\% for Full. Both differences are non-significant ($p=0.43$ and $0.66$), the discordant pairs are balanced (254/273 and 162/171), and the point estimates slightly favor the control. A non-significant difference from a single seed does not establish equivalence; it means that no advantage of the acoustic content was detected.
\textbf{(3) Regularization alone performs comparably.} An RGB-only model trained with label smoothing shows no significant difference from Full ($p=0.79$ and $0.39$).
\textbf{(4) A perfect class prior would help far more.} PCE-oracle reaches 99.22\% and 99.70\%, so the fusion pathway can exploit a clean class signal. Full sits at the level of the noisy predicted label, far below this ceiling.

These results do not show that the waveforms are acoustically meaningless: per-class analysis shows the largest audio dependence for actions with characteristic sounds such as sneezing or coughing (Table~\ref{tab:alignment}). They show that, for this recognizer and benchmark, \emph{we detect no advantage of the acoustic content over a direct representation of $\chat$}: the accuracy that the audio branch adds is also obtained by a model that receives no audio.

\section{Discussion}
\label{sec:discussion}

\begin{table}[t]
  \centering
  \caption{Audio contribution by action category (X-Sub; original training run of Sec.~\ref{sec:gain}, not the control runs of Sec.~\ref{sec:control}). \textbf{Drop} (pp) $=\mathrm{Acc}(\text{Full})-\mathrm{Acc}(\text{ablation})$; positive values mean the ablation hurts. A-zero: audio-zero; A-shuf: audio-shuffle; C-shuf: class-shuffle. \textbf{Alignment gap} $=\text{Drop}_{\text{A-shuf}}-\text{Drop}_{\text{C-shuf}}$. Bottom: per-class highlights ranked by $\text{Drop}_{\text{a0}}$ (audio-zero); [S] marks sound-salient classes.}
  \label{tab:alignment}
  \small
  \begin{tabular}{l cccc}
    \toprule
    & \multicolumn{3}{c}{\textbf{Drop (pp)}} & \textbf{Alignment} \\
    \cmidrule(lr){2-4}
    \textbf{Group} & \textbf{A-zero} & \textbf{A-shuf} & \textbf{C-shuf} & \textbf{gap} \\
    \midrule
    Sound-salient (20 classes) & 0.22 & 0.24 & $-$0.09 & 0.33 \\
    Weak audio (40 classes)    & 0.36 & 0.25 & $-$0.10 & 0.35 \\
    \midrule
    All (60 classes)           & 0.32 & 0.25 & $-$0.10 & 0.35 \\
    \bottomrule
  \end{tabular}

  \vspace{6pt}
  \begin{tabular}{cl cccc}
    \toprule
    & \textbf{Action} & \textbf{Full} & \textbf{A-zero} & \textbf{C-shuf} & $\textbf{Drop}_{\textbf{a0}}$ \\
    \midrule
    \multicolumn{6}{l}{\emph{Audio removal hurts most}} \\
    {[S]} & sneeze/cough            & 79.3 & 76.8 & 80.1 & $+$2.5 \\
          & reading                 & 89.7 & 87.9 & 89.4 & $+$1.8 \\
          & giving sth.\ to other   & 97.1 & 95.3 & 96.4 & $+$1.8 \\
    \midrule
    \multicolumn{6}{l}{\emph{Audio removal helps}} \\
    {[S]} & rub two hands           & 88.8 & 89.5 & 89.9 & $-$0.7 \\
          & play with phone/tablet  & 93.8 & 94.2 & 95.3 & $-$0.4 \\
    {[S]} & typing on keyboard      & 94.2 & 94.5 & 94.5 & $-$0.3 \\
    \bottomrule
  \end{tabular}
\end{table}

\begin{table}[t]
  \centering
  \caption{Sample-level disagreement between the audiovisual model and the RGB-only EPAM-Net on X-Sub ($n=16{,}487$; original training runs of Sec.~\ref{sec:gain}). Of 838 disagreements (5.1\%), the audiovisual model alone is correct on 417, EPAM-Net alone on 307, and both are wrong with different predictions on 114 (McNemar $p=4.9\times10^{-5}$ on the 417/307 split). Top-3 confusion pairs by count.}
  \label{tab:disagree}
  \small
  \begin{tabular}{llc}
    \toprule
    \multicolumn{3}{l}{\emph{(a) Cases corrected by the audiovisual model (EPAM-Net wrong, audiovisual correct)}} \\
    \midrule
    \textbf{Ground truth} & \textbf{EPAM-Net predicts} & $n$ \\
    \midrule
    writing                & typing on keyboard & 16 \\
    play with phone/tablet & typing on keyboard & 12 \\
    wear a shoe            & take off a shoe    & 12 \\
    \midrule
    \multicolumn{3}{l}{\emph{(b) Cases misclassified by the audiovisual model (audiovisual wrong, EPAM-Net correct)}} \\
    \midrule
    \textbf{Ground truth} & \textbf{Audiovisual predicts} & $n$ \\
    \midrule
    rub two hands & clapping               & 17 \\
    writing       & play with phone/tablet & 10 \\
    reading       & writing                & 7 \\
    \bottomrule
  \end{tabular}
\end{table}

\textbf{Per-category and sample-level analysis.}
Using the original training runs of Sec.~\ref{sec:gain} on X-Sub, Table~\ref{tab:alignment} decomposes the perturbation effects by action category, separating 20 sound-salient from 40 weak-audio classes, and Table~\ref{tab:disagree} lists the most frequent confusions on which the audiovisual model and the RGB-only EPAM-Net disagree. Removing audio hurts most for \emph{sneeze/cough} ($+$2.5\,pp), \emph{reading}, and \emph{giving something to other} ($+$1.8\,pp each), and slightly helps for a few classes such as \emph{rub two hands} ($-$0.7\,pp). At the sample level, the audiovisual model corrects EPAM-Net errors between classes with similar motion but different typical sounds (\emph{writing} predicted as \emph{typing on keyboard}, 16 clips) and makes errors between classes with similar typical sounds (\emph{rub two hands} predicted as \emph{clapping}, 17 clips). Because the two models are trained separately, these differences cannot be attributed to the audio input alone.

\textbf{Interpreting the result.}
The control compares predictive accuracy; it does not identify a mechanism directly. One explanation consistent with the results is the following. Each waveform is generated from the video and a prompt that names $\chat$. For a small audio encoder trained from scratch, a cheap way to reduce the loss is to recover $\chat$ from coarse, class-typical acoustics. Because $\chat$ comes from a large vision-language model that has seen the same frames, the audio branch may effectively route a second, independently trained visual classifier's vote into the fusion. Tables~\ref{tab:alignment} and~\ref{tab:disagree} are consistent with this reading. First, the sensitivity to cross-class mismatch is nearly identical for sound-salient and weak-audio classes (alignment gap 0.33 vs.\ 0.35\,pp). Second, removing audio costs \emph{more} on average for weak-audio classes than for sound-salient ones (0.36 vs.\ 0.22\,pp), the opposite of what one would expect if the audio supplied sound-specific evidence. Third, the cases that the audiovisual model corrects and those it misclassifies relative to EPAM-Net involve classes that differ, or coincide, in their typical sounds; neither pattern requires the audio to match the specific clip, which is consistent with the absence of a detected accuracy loss under within-class shuffling (Table~\ref{tab:ablation}). On this reading, the useful component of the pipeline is the vision-language model's semantic knowledge, and the audio generator is a lossy, expensive channel for it. As PCE-pred shows, providing $\chat$ to the recognizer directly yields comparable accuracy without synthesizing any audio.

\textbf{Proposed adaptations for robot learning.}
The comparison we ran can be adapted wherever generated signals are conditioned on semantics that a policy could also receive directly. Examples include observations augmented by text-conditioned inpainting of objects and scenes~\citep{yu2023rosie,chen2023genaug} and policies that act on video plans generated from language instructions~\citep{du2023unipi}. For a policy that already receives the task instruction, the comparison should preserve that input and test the additional benefit of generated observations or plans. If a separate semantic predictor supplies conditioning unavailable to the baseline policy (as the vision-language model does in our pipeline), its output should also be provided directly in a control. For observation augmentation, task-specific controls are needed to separate semantic access from benefits due to visual diversity and invariance learning. These adaptations remain proposals and have not been evaluated on robot policies, and we make no claim about where the gains of the cited methods come from.

\textbf{A control protocol for generated training signals.}
We suggest reporting the following alongside any gain attributed to generated data:
\begin{enumerate}
  \item \emph{Conditioning-matched control.} Replace the generated content with a learned embedding of the generator's conditioning variable (class label, instruction embedding, goal specification), with an identical training recipe. If no advantage of the generated signal over this control is detected, this comparison gives no basis for attributing the gain to the generated content.
  \item \emph{Within-condition shuffle.} Permute generated samples among inputs that share the same conditioning to test whether instance-specific content matters. Our class-shuffle (Sec.~\ref{sec:gain}) permutes audio within ground-truth classes; we did not run a shuffle within groups that share the same predicted label $\chat$.
  \item \emph{Regularization-matched control.} Remove the generated signal but add a matched regularizer (e.g., label smoothing or noise injection) to test whether the gain is generic.
  \item \emph{Oracle ceiling.} Condition on ground truth to bound what a perfect prior can contribute through the same pathway, and mark it as non-deployable.
  \item \emph{Paired tests across seeds.} Compare per-sample outcomes (per-episode success on matched initial conditions, for policies) with a paired test such as McNemar's, report discordant counts, and repeat over seeds.
\end{enumerate}
In our setting, items 1 and 4 each cost one additional training run and require no new data.

\section{Limitations}
\label{sec:limitations}

The control experiment uses a single seed. The observed differences are small and non-significant, but non-significance does not establish equivalence, we have not yet measured seed variance, and multi-seed runs are needed to report mean and standard deviation. The control runs use a smaller global batch than the runs in Sec.~\ref{sec:gain}; comparisons within each set are internally consistent, but numbers should not be compared across the two sets. We did not re-run a plain RGB-only baseline under the control setting, so we cannot quantify how much label smoothing improves over it, and its $\epsilon$ was selected by test accuracy. The predicted-label control matches only the Top-1 label $\chat$, not the generator's full conditioning (the video and the generated description). The study covers one benchmark, one vision-language model, one video-to-audio model, and one fusion architecture with a small audio encoder trained from scratch; a pretrained audio encoder or richer fusion might extract information that ours does not. NTU RGB+D has no recorded audio, so we cannot say how real audio would behave in the same setting. Finally, we evaluate human activity recognition rather than executable robot actions or closed-loop control; the adaptations proposed for policy learning are untested.

\section{Conclusion}
\label{sec:conclusion}

We synthesized a missing audio modality for NTU RGB+D~60 with a quality-gated generative pipeline and observed gains under baseline comparisons, test-time ablations, and perturbation analyses. A predicted-label control found no statistically significant advantage of the synthesized audio over a waveform-free embedding of the generator's predicted label, and label smoothing without audio performed comparably. Attributing improvements to generative priors therefore requires separating what a generated signal adds from what its conditioning already provides. We release NTU60-AUDIO and propose adaptations of this comparison for robot learning, leaving their policy-level validation to future work.

\clearpage
\bibliography{refs}

\end{document}